\documentclass{techreport}
\newcommand{\role}[1]{\textbf{\sffamily #1:}}

\renewcommand{\reportshorttitle}{WorkX}
\renewcommand{\reportdate}{\today}
\newcommand{\reportorganization}{DreamX Team}
\newcommand{\reportpdftitle}{WorkX: A Privacy-first and Cost-efficient \\AI Assistant}
\newcommand{\reportpdfauthor}{First Author, Second Author}
\newcommand{\reportpdfsubject}{Research topic}
\newcommand{\reportpdfkeywords}{keyword one, keyword two}

\title{\reportpdftitle}
\affiliation[]{\textbf{AMAP, Alibaba Group}}
\abstract{As desktop agents become increasingly integrated into everyday workflows, their reliance on cloud inference raises concerns about data privacy and inference costs. Recent advances have enabled on-device models to handle a wide range of desktop tasks. However, complex, long-horizon tasks often require the complementary capabilities of local and cloud models. We present \textbf{WorkX}, a desktop agent that integrates on-device and cloud inference. At each turn, WorkX selects a model based on reasoning complexity and anticipated tool use. WorkX maintains model-specific working contexts over a shared execution history, enabling incremental context updates across model switches under different token budgets. Building on this shared history, the desktop client provides a unified view of tool calls and generated artifacts, allowing users to steer ongoing tasks in real time. To sustain efficient inference within the computational and thermal limits of consumer devices, WorkX combines mixed-precision quantization, speculative decoding, hierarchical state caching, and adaptive thermal control. We compare hybrid and cloud-only inference across nine simulated multi-turn conversations. Hybrid inference reduces cloud token consumption by \textbf{42.61\%} and estimated API charges by \textbf{38.05\%}, while the mean composite score decreases from 95.53 to 86.44. In separate on-device tests, our optimizations yield decoding speedups of \textbf{2.83$\times$} on LFM3-1.7B and \textbf{3.40$\times$} on MiniCPM-V-4.7-35B-A3B over their respective BF16 baselines. These results suggest that local--cloud collaboration can help desktop agents balance task performance and inference efficiency.
}
\metadata[Project]{\url{https://workx-app.pages.dev}}
\metadata[Github]{\url{https://github.com/AMAP-ML/WorkX}}

\newif\ifshowacknowledgments
\showacknowledgmentsfalse

\usepackage{amsmath}
\usepackage{amssymb}
\usepackage{array}
\usepackage{colortbl}
\usepackage{enumitem}
\usepackage{fancyhdr}
\usepackage{float}
\usepackage{xurl}

\definecolor{BrandPurple}{HTML}{7366CC}
\definecolor{BrandCyan}{HTML}{00B4E5}
\definecolor{LightGray}{HTML}{F5F5F5}
\definecolor{TableRowAlt}{HTML}{EAF4FB}
\definecolor{HeaderGray}{HTML}{888888}
\definecolor{TableRule}{HTML}{AEBBC5}

\newcommand{\reporttablehead}[1]{\textcolor{ReportText}{\textbf{#1}}}

\newcolumntype{L}[1]{>{\raggedright\arraybackslash}m{#1}}
\newcolumntype{C}[1]{>{\centering\arraybackslash}m{#1}}

\newtcolorbox{highlight}{
    colback=BrandCyan!5,
    colframe=BrandCyan,
    arc=2pt,
    boxrule=0.8pt,
    left=6pt, right=6pt, top=4pt, bottom=4pt,
    breakable
}

\newtcolorbox{keyfinding}{
    colback=BrandPurple!5,
    colframe=BrandPurple,
    coltitle=white,
    fonttitle=\bfseries,
    title=Key Finding,
    arc=2pt,
    boxrule=1pt,
    left=6pt, right=6pt, top=4pt, bottom=4pt,
    breakable
}

\newtcolorbox{tipbox}[1]{
    colback=ReportSurface,
    colframe=ReportPrimary,
    coltitle=white,
    fonttitle=\bfseries,
    title=#1,
    arc=2pt,
    boxrule=1pt,
    left=6pt, right=6pt, top=4pt, bottom=4pt,
    breakable
}

\fancypagestyle{plain}{%
    \fancyhf{}
    \fancyhead[L]{\footnotesize\color{HeaderGray}\sffamily \reportshorttitle}
    \fancyhead[R]{\footnotesize\color{HeaderGray} \thepage}
    \fancyfoot[C]{}

}

\fancypagestyle{firstpage}{%
    \fancyhf{}
    \fancyhead[L]{\small\sffamily\color{ReportPrimary} \reportorganization}
    \fancyhead[R]{\small\color{HeaderGray} \reportdate}
    \fancyfoot[C]{\footnotesize\color{gray}\thepage}

}

\usepackage{bm}

\hypersetup{
  pdftitle={\reportpdftitle},
  pdfauthor={\reportpdfauthor},
  pdfsubject={\reportpdfsubject},
  pdfkeywords={\reportpdfkeywords}
}
\begin{document}
\maketitle
\thispagestyle{firstpage}
\section{Introduction}
\label{sec:introduction}
Large language models (LLMs) have become increasingly capable of reasoning and using tools~\citep{yao2023react,yang2024sweagent}. These capabilities enable desktop agents to perform complex tasks involving file manipulation, cross-application coordination, and artifact generation~\citep{trivedi2024appworld,wang2024officebench,xie2024osworld}. In long-horizon desktop tasks, agents often process personal documents and gather and update information through multiple rounds of tool interactions. Relying on cloud models to process such data and growing interaction histories raises privacy concerns and can incur high inference costs.

Recent advances in small language models and efficient inference have enabled on-device models to handle a growing range of everyday desktop tasks on consumer devices. Within a single long-horizon task, on-device models can efficiently handle some requests, while others may require the stronger reasoning capabilities of cloud models. For example, a cloud model may perform complex data analysis to generate a sales report, while an on-device model can explain why an order was excluded by consulting the relevant filtering rules and records. 
Varying demands across turns motivate local--cloud collaboration, but dependencies between turns make it harder to maintain execution continuity when switching models.

Prior work has explored cost-aware model selection~\citep{ding2024hybrid,ong2025route}, local--cloud collaboration~\citep{narayan2025collaboration}, and multi-turn routing and delegation~\citep{shi2026edgewise,zhang2026mtrouter,zhang2026hera}. However, building a practical hybrid desktop agent still presents three interconnected challenges. First, model routing must adapt to evolving model capabilities and changing task requirements while balancing task performance and inference costs. Second, differences in context capacities, tool configurations, and inference interfaces across heterogeneous models complicate execution continuity and consistent user interaction. Third, frequent model invocations and growing interaction histories make sustained on-device inference challenging under the computational, memory, and thermal constraints of consumer devices.

To address these challenges, we present \textbf{WorkX}, a desktop agent that enables local--cloud collaboration through a unified execution framework (Figure~\ref{fig:handoff}). The core design of WorkX is to dynamically select a model for each turn while maintaining shared task state throughout the session. Specifically, an on-device classifier predicts the task domain from the current request and recent dialogue and estimates request difficulty based on reasoning complexity and anticipated tool use. The router uses the estimated difficulty to select between on-device and cloud inference. By separating task assessment from model selection, WorkX allows the routing policy to adapt flexibly to evolving model capabilities and diverse task requirements.

To maintain execution continuity across model switches, WorkX shares a workspace and a complete execution history across models while preserving model-specific working contexts and tool configurations. When a model resumes execution, WorkX selectively incorporates new execution records and compresses earlier interactions as needed according to its tool configuration and context budget. This incremental approach reduces redundant context processing while making effective use of each model's context capacity. The desktop client draws on the same execution history to provide a unified view of task execution. Users can inspect tool calls, their results, and generated artifacts across models, even when some records are omitted from the active model's working context. Real-time task steering, tool approval, and session state synchronization allow users to monitor and guide task execution throughout the interaction.

When execution shifts from the cloud to the device, the efficiency of resuming inference also depends on the reuse of previous inference states. As interaction histories grow, reprocessing existing contexts increases response latency, while retaining all inference states consumes substantial memory. WorkX employs hierarchical caching to efficiently reuse and restore inference states within limited memory budgets. The on-device runtime further combines mixed-precision quantization and speculative decoding to reduce memory consumption and improve decoding throughput. To support sustained inference, WorkX dynamically adjusts the computational workload based on device temperature and fan speed, balancing response latency and thermal constraints.

Our evaluations on Harness-Bench and WorkBuddy Bench demonstrate that WorkX achieves competitive performance on desktop tasks in its cloud-only configuration. In separate on-device experiments, our optimizations yield decoding speedups of over 2.8$\times$ on two models of different sizes relative to their respective BF16 baselines. To investigate the cost--performance trade-off of local--cloud collaboration, we compare hybrid inference with cloud-only execution across nine simulated multi-turn conversations. Hybrid inference reduces cloud token consumption by 42.61\% and estimated API charges by 38.05\%, while the mean composite score decreases from 95.53 to 86.44. Notably, cloud token savings vary substantially even among conversations with the same proportion of locally executed turns (Figure~\ref{fig:routing}). This finding highlights the importance of accounting for tool calls and context processing over complete execution trajectories when evaluating the benefits of local--cloud collaboration. We summarize our contributions as follows:
\begin{itemize}[leftmargin=*,nosep]
\item \textbf{A unified local-cloud harness.} We combine task-aware routing with state management to enable collaborative task execution across heterogeneous models with different context capacities and tool configurations.
\item \textbf{An efficient on-device inference runtime.} We integrate inference acceleration, hierarchical state reuse, and adaptive thermal control to support efficient on-device inference in hybrid local-cloud workflows.
\item \textbf{An interactive desktop client.} We leverage the shared history to provide a unified view of task execution across models, allowing users to monitor and steer tasks independently of model-specific working contexts.
\item \textbf{A comprehensive system-level evaluation.} We evaluate the cloud-only performance of WorkX on 560 desktop tasks across two benchmarks. Through multi-turn interactions and separate on-device experiments, we characterize the cost-performance trade-off of hybrid inference and the efficiency of on-device inference.
\end{itemize}

\section{Related Work}
\label{sec:related}
\textbf{LLM Routing.} LLM routing aims to balance task performance and inference cost. Early approaches select models based on predicted query difficulty~\citep{ding2024hybrid} or learned preferences over model responses~\citep{ong2025route}. Model cascades use response quality to determine whether to invoke additional models~\citep{chen2024frugalgpt}. Cascade routing~\citep{dekoninck2025unified} unifies these two approaches within a common optimization framework. Recent work extends model routing to multi-turn interactions and agentic tasks. MTRouter~\citep{zhang2026mtrouter} jointly encodes interaction histories and candidate models to estimate turn-level model utility, while OpenSquilla~\citep{liu2026agentic} selects models at each execution step based on task requirements, execution states, and potential risks. In local--cloud settings, Hera~\citep{zhang2026hera} learns step-level coordination policies between on-device and cloud models. EdgeWise~\citep{shi2026edgewise} employs an on-device model as the primary solver and selectively delegates critical steps to a cloud model. For desktop agents, WorkX estimates task difficulty at each user turn based on reasoning complexity and anticipated tool usage. By separating task assessment from model selection, WorkX supports flexible routing between on-device and cloud models.

\textbf{Agent Memory and Context Management.} Agents rely on memory and context management to retain historical information and reuse prior experience across tasks. MemGPT~\citep{packer2023memgpt} employs a hierarchical memory architecture to manage long-term interactions, while SkillClaw~\citep{ma2026skillclaw} distills experience from interaction trajectories across users to continuously refine reusable skills. 
To address context growth in long-horizon tasks, ACON~\citep{kang2026acon} compresses observations and interaction histories, while ReSum~\citep{wang2026resum} uses reinforcement learning to enable models to organize their reasoning trajectories through self-summarization. Other studies focus on explicit task state management by separating semantic state from execution evidence~\citep{zheng2026handoff} or maintaining task state outside the execution context through independently verified updates~\citep{ma2026longhorizon}. Recent work further explores context transfer across heterogeneous models. A systematic study of model handoffs~\citep{ganz2026handoff} shows that the benefits of retaining interaction history depend on the direction of model switching. AgentBaton~\citep{li2026agentbaton} compares direct transfer of interaction history with on-demand access to execution logs. To support repeated switches between on-device and cloud models, WorkX maintains independent working contexts over a shared execution history. When a model resumes execution, WorkX selectively incorporates new records and independently compresses earlier interactions to fit its token budget.

\textbf{Efficient On-Device Inference.} Compact vision--language models have demonstrated
efficient inference on resource-constrained
devices~\citep{chu2023mobilevlm,chu2024mobilevlm}. Prior work reduces the memory footprint of LLMs through weight quantization~\citep{dettmers2024spqr,lin2024awq,li2024norm} and improves generation throughput through speculative decoding~\citep{leviathan2023fast,cheng2026dspark}. For mixture-of-experts models, expert prefetching and scheduling further alleviate weight-loading bottlenecks under limited memory budgets~\citep{yi2025edgemoe,openbmb2026minicpmv}. Prefix caching reduces redundant computation across interaction turns~\citep{gao2024cachedattention,zheng2024sglang}. Recent studies extend this mechanism to hybrid architectures by jointly managing KV caches and recurrent states~\citep{pan2025marconi,pan2026histate}. ThermE~\citep{lu2026therme} further explores sustained inference under thermal constraints by predicting device thermal headroom. In hybrid local--cloud desktop agents, on-device models must resume inference efficiently after model switches while limiting heat buildup during sustained execution. Building on mixed-precision quantization, expert scheduling, and speculative decoding, WorkX employs hierarchical caching to efficiently restore multiple types of inference states. Adaptive thermal control further balances response latency and device thermal constraints.

\textbf{Desktop Agents.} Recent desktop agents integrate task execution, progress monitoring, and artifact management into a unified interface. Claude Cowork~\citep{anthropic2026cowork} and WorkBuddy~\citep{tencent2026workbuddy} enable users to manage complex office tasks and review generated artifacts, while the Codex App~\citep{openai2026codex} supports parallel task management and code review. Maka~\citep{apache2026maka} further leverages persistent execution logs to support task resumption, model switching, and real-time interaction. 
Frequent local--cloud switches can make it harder for users to monitor and control task execution.
WorkX provides a unified view of task execution across models, allowing users to inspect tool calls and generated artifacts independently of each model's working context. Users can also steer ongoing tasks in real time and track resource consumption across inference backends.
\section{WorkX Framework}
\label{sec:method}

\begin{figure}[t]
\centering
\includegraphics[width=\linewidth]{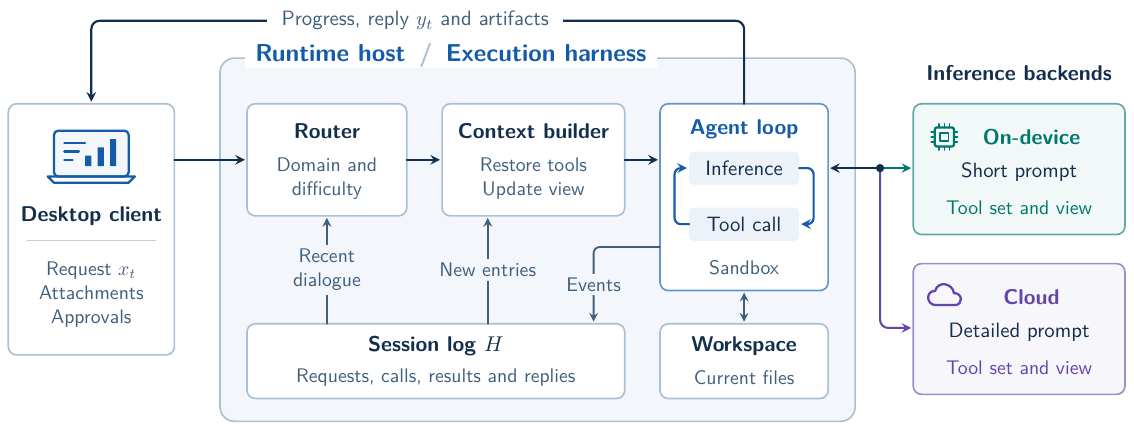}
\caption{\textbf{WorkX architecture.} The harness routes each turn before constructing the model input. Both backends use the same runtime to invoke tools, record observations, and update workspace files.}
\label{fig:handoff}
\end{figure}

WorkX is a desktop agent that can switch between on-device and cloud models over the course of a task. As shown in Figure~\ref{fig:handoff}, the system comprises a desktop client, an execution harness, and two inference backends. WorkX maintains task state for the duration of a session and selects a backend for each user turn. Both models operate on the same workspace and draw on a common execution history. Each model retains its own tool configuration and working context across turns.

At turn $t$, the client forwards the user request $x_t$ and its attachments to the runtime host. The harness selects a backend based on the request and recent dialogue, restores the tools available to the selected model, and constructs its input within the context window. The model can respond directly or issue a tool call. For each call, the host checks permissions, executes the operation under the applicable sandbox constraints, and returns the observation to the model. This loop continues until the model generates a final response $y_t$. The client displays progress, collects any required approvals, and presents the resulting artifacts.

Let $z_t$ denote the ordered sequence of tool calls and observations at turn $t$. WorkX records each completed turn as $h_t=(x_t,z_t,y_t)$ in a session log. The history available at the start of turn $t$ is $H_{<t}=(h_1,\ldots,h_{t-1})$. The log preserves what the agent observed at the time of each operation, while the workspace holds the latest versions of the files. Together, they provide the persistent state from which either model can resume the task.

\subsection{Harness Design}
\label{sec:harness}

The harness provides a common execution interface for both models. While both backends share tool execution and storage, the harness tailors the available tools and conversation history to the selected model’s capabilities and context window at each turn.

\subsubsection{WorkX Capabilities}
\label{sec:capabilities}

WorkX supports file operations, code execution, web search, and the creation and editing of Word documents, Excel workbooks, and PowerPoint presentations. The agent can combine these operations within a task, revise its plan in response to tool observations, and inspect and correct the resulting files before delivery.

We extend these capabilities through skills and external tools. Skills provide reusable instructions for carrying out a task, operating the relevant tools, and checking the results. WorkX integrates external tools and services through the Model Context Protocol (MCP). It also supports browser interaction, scheduled tasks, delegation to subagents, and memory management.

\subsubsection{On-Device and Cloud Harnesses}
\label{sec:profiles}

The two backends differ in context length, tool use capabilities, and inference cost. Including every tool definition in each request would consume part of the context window even when few tools are needed. We therefore configure the system prompt, the default tools, and the tools available on demand separately for each backend. Both configurations share the agent loop, tool implementations, permission checks, sandbox, and session storage.

\textbf{Tool availability.}
The on-device harness uses a concise system prompt and exposes a core set of tools for file access, command execution, and skill invocation by default. The cloud harness provides more detailed instructions and access to a broader set of tools. Both models can use \texttt{ToolSearch} to load groups of related tools along with their parameter definitions and usage instructions. Activating a skill can also load the tools required by its procedure. This limits the space occupied by optional tools to those loaded for the task.

\textbf{Restoring tool state.}
The set of tools visible to a model evolves during execution. For each session branch, the host records tool additions and removals separately for the device and the cloud. When a backend resumes execution, the host restores its tool set from the backend configuration and the events on the active branch. It filters out tools that are no longer available before constructing the model input and checks current permissions at each invocation.

\textbf{Bounding tool output.}
Observations returned by tools become part of the input to subsequent model calls. To bound the aggregate size of concurrent file reads, the harness allocates a shared output budget to each batch based on the remaining context capacity. For paginated reads, the host tracks progress using successfully returned content. 
It verifies the file version before resuming a read to avoid mixing pages across revisions.

\subsubsection{Model Routing}
\label{sec:model-routing}

\begin{figure}[H]
\centering
\includegraphics[width=\linewidth]{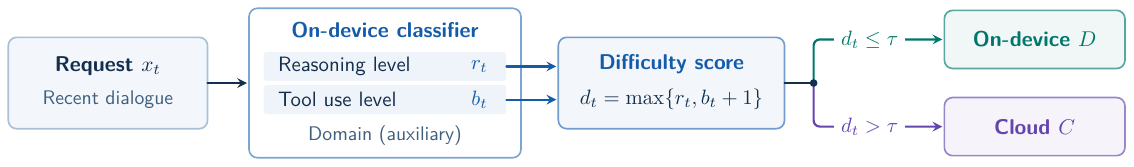}
\caption{\textbf{Model routing.} When both backends are eligible, the router compares the difficulty score $d_t$ with $\tau$.}
\label{fig:model-routing}
\end{figure}

At each turn, WorkX estimates the work required by the current request and selects a model (Figure~\ref{fig:model-routing}). One execution attempt may invoke that model multiple times as tools return new observations.

\textbf{Difficulty estimation.}
An on-device classifier takes the request $x_t$ and up to two preceding user--assistant exchanges as input. It predicts the reasoning level $r_t\in\{1,2,3,4\}$, and a tool use level $b_t\in\{0,1,2,3\}$. The four tool use levels correspond to 0, 1--3, 4--10, and at least 11 anticipated calls. The reference implementation shifts $b_t$ up by one to match the reasoning scale and takes the higher of the two levels.

\textbf{Backend selection.}
In our hybrid experiments, the router selects between the on-device model $D$ and the cloud model $C$ using a threshold $\tau$. When both are eligible, the rule is
\begin{equation}
  d_t=\max\{r_t,b_t+1\},\qquad
  m_t=\begin{cases}
    D, & d_t\leq \tau,\\
    C, & d_t>\tau.
  \end{cases}
  \label{eq:workx-routing}
\end{equation}
If only one backend is available and compatible with the input, the router selects it directly. If a local attempt fails and the session permits a cloud retry, the host first attempts to restore checkpointed files for which it detects no conflicting edits.

\textbf{Extension to multiple models.}
A capability matrix could index models by domain and difficulty. Within the predicted domain, the router would pool models at or above the estimated level, remove duplicates, and choose the lowest-cost eligible model. 

\subsubsection{Context Management}
\label{sec:working-context}

\begin{figure}[t]
\centering
\includegraphics[width=\linewidth]{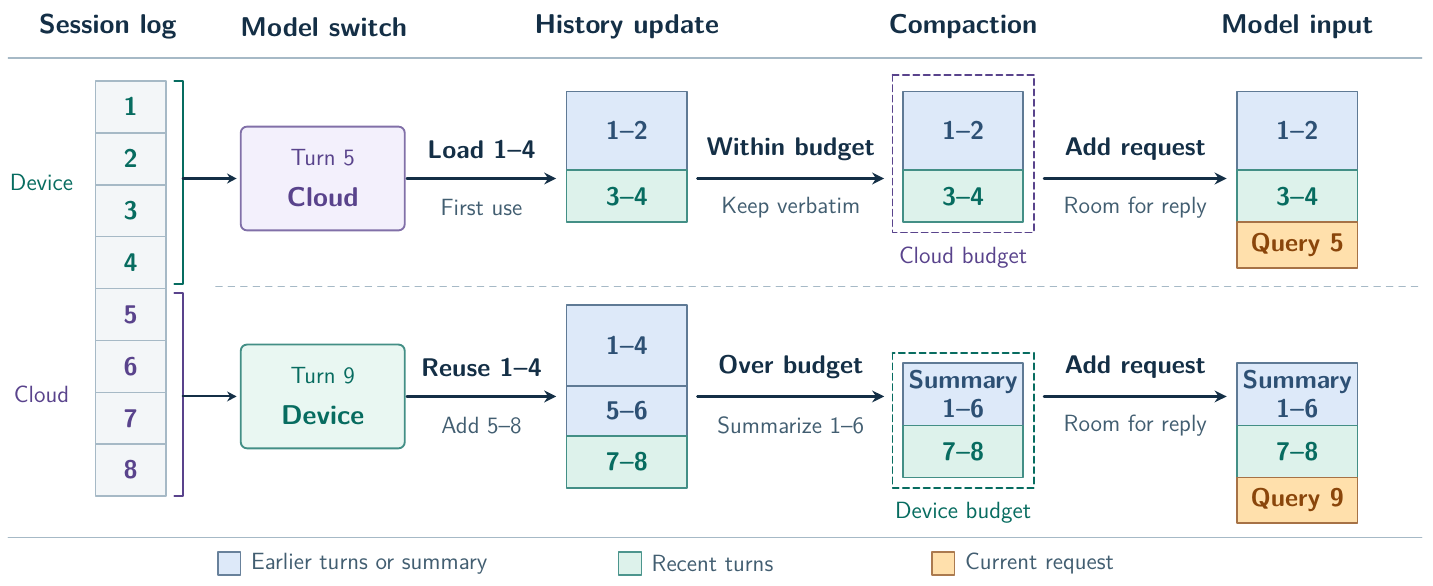}
\caption{\textbf{Context management across two model switches.} At turn~5, the cloud model receives the requests and replies from turns~1--4. At turn~9, the on-device model reuses its saved view of turns~1--4 and adds the requests and replies from turns~5--8. The on-device budget requires summarizing turns~1--6, while the requests and replies from turns~7--8 fit verbatim. Dashed outlines indicate the two history budgets.}
\label{fig:resume}
\end{figure}

The router uses recent dialogue to select a model, but executing the request may require information from much earlier turns. TerminalHorizon~\citep{zou2026scaling}
similarly constructs long-horizon tasks in which later
stages depend on earlier evidence and artifacts.  WorkX retains the full session log $H_{<t}$ and maintains a separate working view for each model. Each model can thus retain history according to its own context budget (Figure~\ref{fig:resume}).

\textbf{Incremental updates.}
Let $m=m_t$ be the model selected for turn $t$. The harness restores the model's saved view $C_m$ and a cursor $p_m$ marking the last log entry incorporated into that view. If the history through $p_m$ still matches the active session branch, the harness processes only the new entries $\Delta H_{m,t}$ between the cursor and the current request $x_t$. On first use or when the prefix has changed, it rebuilds the view from the active branch.

Before appending new records, the harness applies a model-specific projection $\Pi_m$ to select the messages to include in $C_m$. A model can retain its own tool calls and observations. For a turn $i$ completed by the other backend, the harness retains only the request and final response by default, so $\Pi_m(h_i)=(x_i,y_i)$. This avoids replaying tool calls in a potentially incompatible format. The full trace $z_i$ remains in the log. If the other backend was interrupted, the harness provides the original request and any recorded workspace changes, indicating whether the change record is complete, partial, or unavailable.

\textbf{Independent compaction.}
After restoring the selected model's tools, the harness accounts for the $q_{m,t}$ tokens occupied by the system prompt, active tool definitions, and current request. It reserves $a_{m,t}$ tokens for the reply, leaving a history budget of
\begin{equation}
  B_{m,t} = W_m - q_{m,t} - a_{m,t},
  \label{eq:context}
\end{equation}
where $W_m$ is the model's context window in tokens. If the saved view and the projected messages together exceed $B_{m,t}$, the harness folds older exchanges into a rolling summary. It preserves recent messages whenever possible and keeps pending tool calls together with their associated messages. Compaction leaves the shared log and the other model's view intact.

When the turn completes, the harness appends $h_t$ to the log and updates only the active model's view and cursor. Reusing a saved view reduces the work required to assemble the context. The input token count still depends on the full prompt submitted at each model call.

\subsection{On-Device Inference}
\label{sec:device}

WorkX uses \texttt{llama.cpp} for cross-platform inference and supports MLX on Apple silicon. Two characteristics of desktop agent workloads shape our inference design. First, dialogue history and tool outputs accumulate across turns, increasing context length and consequently inference latency and memory usage. Second, sustained inference during long-running tasks can lead to excessive heat and fan noise. Given these constraints, we focus on model selection and quantization, inference optimization, and adaptive thermal control.

\subsubsection{Model Selection and Weight Quantization}
\label{sec:device-quantization}

We considered a range of recent models with strong reported performance, including those from the LFM3, MiniCPM, and Granite families. For long-context inference, a key consideration was the number of full-attention layers. In each such layer, both the KV cache size and the attention cost per decoding step grow linearly with context length. We therefore favored hybrid models over those that use full attention throughout, such as Granite 4.2-8B~\citep{ibm2026granite} and MiniCPM5-2B~\citep{openbmb2026minicpm5}.

WorkX uses two hybrid models. For routine tasks, we use the lightweight LFM3-1.7B~\citep{liquidai2026lfm3} with 4-bit weights. It combines 6 full-attention, 5 sliding-window attention, and 13 convolutional layers. For more complex tasks, we use MiniCPM-V-4.7-35B-A3B (A3B), a mixture-of-experts (MoE) model with 10 full-attention and 30 linear-attention layers~\citep{openbmb2026minicpmv}. We quantized its BF16 weights to 3, 4, or 6 bits following the official GGUF per-tensor configuration. Section~\ref{sec:runtime} compares the inference costs of LFM3-1.7B (hybrid) and MiniCPM5-2B (full attention) across context lengths.

\subsubsection{Expert Scheduling Under a Memory Budget}
\label{sec:device-les}

In MoE models such as A3B, each token activates only a few experts per layer. Loading expert weights on demand reduces memory usage but can stall decoding. To overlap SSD reads with computation, we adapted Lookahead Expert Scheduling (LES; \citealp{openbmb2026les}) to MLX. Exploiting the correlation between adjacent layers' hidden states, WorkX applies the next layer's router to the current layer's routing input and prefetches the predicted experts' weights while the current layer executes. The next layer selects experts using its actual input and loads any missing weights on demand.

Caching more experts reduces SSD reads but increases memory use. At startup, WorkX sets the MLX memory budget $M$ based on the device's total and available memory. Before each request, it estimates the memory required for the KV cache and temporary tensors based on the context length and generation limit. It then dynamically adjusts $W$, the maximum number of experts cached per layer during decoding, according to the remaining budget and current memory availability.

\subsubsection{Speculative Decoding}
\label{sec:device-dspark}

WorkX uses DSpark~\citep{cheng2026dspark} to draft multiple tokens in parallel and verify them in a single forward pass of the target model. We further accelerate the verification stage of DSpark through three projection optimizations. First, we streamline backbone projections by using standard MLX quantized matrix multiplication to process all verification positions in a single batch. Second, we fuse the gate and up projections of each expert into a single GPU kernel. Third, we vectorize the 6-bit output projection in A3B. The optimized GPU kernel uses vector dot products to compute prediction scores for all tokens in the vocabulary. Table~\ref{tab:device-verify} reports the cumulative effect of these optimizations on the decoding throughput of A3B.

The benefit of speculative decoding also depends on the length of the uncached input. After a prefix cache hit, the draft model sees only the uncached suffix. Longer suffixes increase the cost per speculative round and slightly reduce the average number of accepted tokens. WorkX therefore switches to standard decoding when the suffix length exceeds a predefined threshold.

\subsubsection{Hierarchical Prefix Caching and State Restoration}
\label{sec:device-cache}

Reusing shared prefixes across turns and tool calls avoids repeated prefill and reduces time to first token~\citep{gao2024cachedattention}. As sessions grow in number and length, retaining all inference state in memory becomes impractical. We therefore design a three-tier prefix cache to balance prefix reuse and memory consumption.

\textbf{Cache hierarchy and state restoration.}
WorkX maintains the live state of the current request in L0 and saves checkpoints at selected token positions. L1 retains recent checkpoints in memory, while L2 persists selected checkpoints on disk (Table~\ref{tab:device-cache}). The contents of each checkpoint depend on the layer type. For full-attention layers, checkpoints reference the KV blocks covering the entire prefix. For other layers, WorkX saves state snapshots at the corresponding token positions. These include the recurrent states of linear attention and short-convolution states in A3B, as well as sliding-window KV pairs and convolutional states in LFM3-1.7B. For each request, WorkX restores the longest matching prefix for which all layer states are available and prefills only the remaining tokens. Table~\ref{tab:device-ttft} reports prefix hit rates and mean time to first token for both models.

\begin{table}[htbp]
\centering
\caption{\textbf{State retention in WorkX's three-tier prefix cache.}}
\label{tab:device-cache}
\small
\renewcommand{\arraystretch}{1.12}
\begin{tabular*}{\linewidth}{@{\extracolsep{\fill}}lL{0.31\linewidth}L{0.47\linewidth}@{}}
\toprule
\reporttablehead{Tier} &
\reporttablehead{Cached state} &
\reporttablehead{Retention policy} \\
\midrule
L0 (runtime) &
Live state of the current request &
Release request-specific state when the request ends. \\
\addlinespace
L1 (memory) &
KV blocks and snapshots for recent checkpoints &
Reuse across requests in the same process. Evict least recently used entries when over budget. \\
\addlinespace
L2 (disk) &
KV blocks and snapshots for selected checkpoints &
Retain within the disk budget for recovery after a session switch or process restart. \\
\bottomrule
\end{tabular*}
\end{table}

\textbf{Checkpoint selection.}
To limit state copying during prefill, WorkX selects up to three checkpoint positions. It saves state after the system prompt and shared tool definitions ($P$), near the end of the input ($E$), and at the start of the last message ($B$). On disk, WorkX prioritizes $P$ and one checkpoint per recent session. It retains $E$ by default to maximize reuse when messages are appended, or $B$ when the next turn will rewrite the final summary.

\subsubsection{Adaptive Thermal Control}
\label{sec:device-thermal}

Sustained on-device inference can generate substantial heat and increase fan noise, degrading the user experience. To mitigate these effects while keeping response latency low, WorkX dynamically adjusts the inference duty cycle $D$, defined as
\[
D = \frac{T_{\mathrm{compute}}}
{T_{\mathrm{compute}} + T_{\mathrm{sleep}}},
\]
where $T_{\mathrm{compute}}$ and $T_{\mathrm{sleep}}$ denote computation and sleep time, respectively. Based on GPU temperature, fan speed, and their trends, WorkX applies different control policies during prefill and decoding. Table~\ref{tab:thermal} evaluates the impact of adaptive thermal control on A3B inference.

\textbf{Prefill.}
WorkX estimates the remaining prefill time from the number of uncached tokens and the current processing rate. During long prefills, it inserts pauses between chunks to limit heat buildup. When thermal conditions permit, WorkX skips these pauses near the end of prefill to reduce time to first token.

\textbf{Decoding.}
Since the output length is unknown in advance, WorkX continuously adjusts the duty cycle based on thermal feedback. It lowers $D$ when fan speed rises rapidly or remains high and gradually increases $D$ as GPU temperature and fan speed stabilize. Full-speed decoding ($D=1$) resumes when fan speed is low and neither signal has increased for a sustained period. To reduce synchronization overhead, WorkX defers GPU synchronization across multiple decoding steps. When throttling is required, it synchronizes the GPU once and determines the pause duration based on the total elapsed time and the target duty cycle.

\subsection{Client Design}
\label{sec:client}

Figure~\ref{fig:desktop} shows how the desktop client connects to the runtime host. The renderer presents the conversation and file previews. It communicates with the Electron main process through an interprocess communication (IPC) interface. The main process forwards requests to the host and relays execution events to the renderer.

\begingroup
\captionsetup[figure]{skip=4pt}
\begin{figure}[htbp]
\centering
\includegraphics[width=\linewidth]{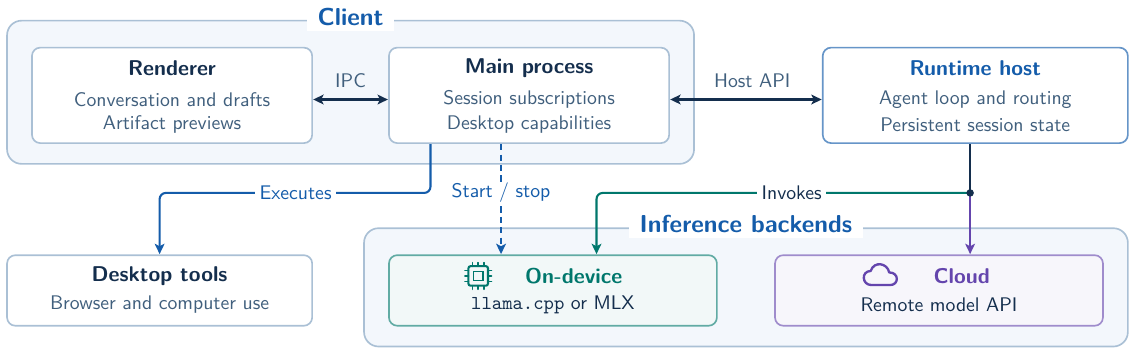}
\caption{\textbf{Process boundaries in WorkX.} The main process manages the lifetime of the on-device inference service (dashed edge). The runtime host selects and invokes the inference backend for each turn.}
\label{fig:desktop}
\end{figure}

The desktop client reconstructs each turn $h_t=(x_t,z_t,y_t)$ from the session log. If the harness passes only $(x_t,y_t)$ to another model (Section~\ref{sec:working-context}), the user can still inspect the tool calls and observations in $z_t$ and quote them in a follow-up.

\subsubsection{Turn Control}
\label{sec:client-turns}

\textbf{Message scheduling.}
While the agent processes $x_t$, the user can queue a new request or send a \emph{steering message} to refine the current task (Figure~\ref{fig:client}). The client marks each message for the next or current turn, and the host maintains separate queues. Each queued request starts a new turn with its own routing decision. The agent adds steering messages to the current context before its next model call. When turn~$t$ ends, the host moves any unprocessed steering messages ahead of queued requests.

\textbf{Tool approval.}
The host pauses a tool call that requires additional file access. The client displays the target path, access mode, and scope, then returns the user's decision with the session and request identifiers. The host uses these identifiers to resume the approved call within turn~$t$.

\begin{figure}[htbp]
\centering
\includegraphics[width=\linewidth]{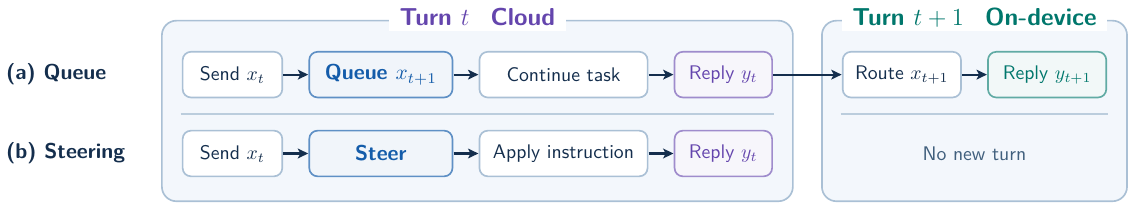}
\caption{\textbf{Turn control.} In (a), the host routes the queued request $x_{t+1}$ to the on-device model after the cloud model returns $y_t$. In (b), the agent applies the steering instruction before producing $y_t$ in the same turn.}
\label{fig:client}
\end{figure}

\subsubsection{Session Synchronization}
\label{sec:client-sync}

\textbf{State initialization.}
When the user opens a session, the client subscribes to updates from the runtime host. It restores the conversation from recent log entries and reads the active turn, queued messages, and pending approvals from a snapshot.

\textbf{Incremental updates.}
The host sends text and tool events in numbered frames. The client buffers frames during initialization, then applies them in order. Text offsets prevent duplicate output.

\textbf{Consistency and recovery.}
The client checks the sequence number of each frame. If it detects a gap or the buffer would exceed 32 frames or 256\,KiB, it resubscribes and restores the session view from the latest snapshot and log (Figure~\ref{fig:recovery}).

\subsubsection{Execution Traces and Artifacts}
\label{sec:client-artifacts}

\textbf{Tool execution.}
The client displays the tool calls and observations in $z_t$ alongside the response $y_t$. In hybrid mode, it also identifies the selected backend. A tool can outlast text generation, so the client tracks each call's status and duration separately.

\textbf{File previews.}
The client matches each write or edit to its result using the turn and tool call identifiers. It lists modified files alongside indexed artifacts. Two successful edits to one file appear as separate calls in the trace and a single path in the file list. When the user opens a workspace file, the client reuses a preview only if the session, path, file size, and modification time match the cached record.

\textbf{Usage accounting.}
The session inspector groups token usage by backend and model. When an on-device request is retried in the cloud, the inspector counts both attempts. It tracks tokens removed by context projection separately from provider cache hits. With partial pricing, it reports the known subtotal as a lower bound on cost.

\textbf{Cloud cost estimate.}
The inspector applies cloud rates to the recorded calls and preserves the observed cache usage. For each category $j$ (uncached input, cache reads, cache writes, or output), let $n_j$ be the token count and $p_j$ the price per token. Let $\Delta n$ denote the number of input tokens removed by context projection across on-device requests that began execution. Pricing these tokens as uncached input gives
\[
  \widehat{P}_{\mathrm{cloud}} =
  p_{\mathrm{in}}(n_{\mathrm{in}}+\Delta n)
  +p_{\mathrm{read}}n_{\mathrm{read}}
  +p_{\mathrm{write}}n_{\mathrm{write}}
  +p_{\mathrm{out}}n_{\mathrm{out}}.
\]

\begin{figure}[htbp]
\centering
\includegraphics[width=\linewidth]{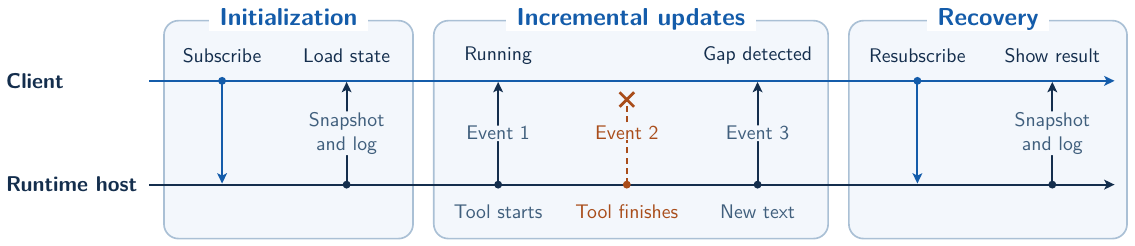}
\caption{\textbf{Session synchronization.} On receiving event~3, the client detects the loss of event~2 and retrieves the result from the log without repeating the tool call.}
\label{fig:recovery}
\end{figure}
\section{Empirical Study}
\label{sec:experiments}
We study the cost and quality of hybrid routing over complete conversations, compare cloud-only agents on desktop tasks, and measure on-device inference performance separately.

\subsection{Experimental Setup}
\label{sec:setup}
\textbf{Multi-Turn Evaluation.}
We compare hybrid routing (Section~\ref{sec:harness}) with archived cloud-only runs on the first nine of ten simulated scenarios, covering 79 turns per configuration. Both configurations used GPT-6 Sol with medium reasoning effort in the cloud. The hybrid configuration used MiniCPM-V-4.7-35B-A3B as its on-device model.

\begin{samepage}
GPT-6 Astra judged each turn without knowing the configuration. The composite score combines task completion (40\%), correctness and grounding (40\%), and continuity and revision (20\%). We average turn scores within each scenario, then weight scenarios equally. We report both the composite score and the task completion subscore out of 100.\par
\end{samepage}

\textbf{Cost Metrics.}
We estimate the API cost of cloud calls for task execution only. We exclude user simulation, judging, other auxiliary calls, tools, device costs, and user time.

\textbf{Desktop Benchmarks.}
Cloud-only WorkX and Codex used GPT-5.6 Sol with high reasoning effort on the 300-task Harness-Bench suite~\citep{yao2026harnessbench}. Table~\ref{tab:desktop-tasks} groups tasks by type of work, from code repair to transaction processing. We report scores by modality in Table~\ref{tab:bench}. Each task earns weighted credit for its outputs and final workspace state, with zero credit for a failed safety check~\citep{yao2026harnessbench}. We report the overall score out of 100, weighting all 300 tasks equally. On WorkBuddy Bench~\citep{tencent2026workbuddybench}, both agents used GPT-6.1 Luna with medium reasoning effort for all 260 tasks.

\begin{table}[!t]
\centering
\caption{\textbf{Desktop tasks by category.} Bars show counts on the same scale for Harness-Bench~\citep{yao2026harnessbench} and WorkBuddy Bench.}
\label{tab:desktop-tasks}
\small
\setlength{\tabcolsep}{3pt}
\begin{minipage}[t]{0.53\linewidth}\vspace{0pt}
\begin{tabular*}{\linewidth}{@{\extracolsep{\fill}}llr@{}}
\toprule
\reporttablehead{Harness-Bench} & & \reporttablehead{Tasks} \\
\midrule
Software Engineering & \textcolor{ReportPrimary}{\rule{64.8pt}{0.55em}} & 81 \\
Business Operations & \textcolor{ReportPrimary}{\rule{56.8pt}{0.55em}} & 71 \\
Systems Engineering & \textcolor{ReportPrimary}{\rule{52.0pt}{0.55em}} & 65 \\
Research and Analysis & \textcolor{ReportPrimary}{\rule{32.0pt}{0.55em}} & 40 \\
Web Development & \textcolor{ReportPrimary}{\rule{21.6pt}{0.55em}} & 27 \\
Content Production & \textcolor{ReportPrimary}{\rule{12.8pt}{0.55em}} & 16 \\
\midrule
\textbf{Total} & & \textbf{300} \\
\bottomrule
\end{tabular*}
\end{minipage}\hfill
\begin{minipage}[t]{0.43\linewidth}\vspace{0pt}
\begin{tabular*}{\linewidth}{@{\extracolsep{\fill}}llr@{}}
\toprule
\reporttablehead{WorkBuddy Bench} & & \reporttablehead{Tasks} \\
\midrule
\rule[-6pt]{0pt}{16.5pt}Code & \textcolor{teal!85!black}{\rule{64.0pt}{0.55em}} & 80 \\
\rule[-6pt]{0pt}{16.5pt}Web & \textcolor{teal!85!black}{\rule{56.0pt}{0.55em}} & 70 \\
\rule[-6pt]{0pt}{16.5pt}Security & \textcolor{teal!85!black}{\rule{48.0pt}{0.55em}} & 60 \\
\rule[-6pt]{0pt}{16.5pt}Office & \textcolor{teal!85!black}{\rule{40.0pt}{0.55em}} & 50 \\
\midrule
\textbf{Total} & & \textbf{260} \\
\bottomrule
\end{tabular*}
\end{minipage}
\end{table}

\textbf{On-Device Evaluation.}
We ran the on-device experiments on an Apple M5 Pro with 48\,GiB of unified memory. We disabled application-level thermal control except when evaluating the controller itself.

\subsection{Effect of Hybrid Routing on Cost and Task Quality}
\label{sec:hybrid}
\textbf{Main Results.}
Across 79 turns per configuration, hybrid routing used 42.61\% fewer cloud tokens than the cloud-only baseline, while estimated cloud API costs fell by 38.05\% (\$7.44). The smaller reduction in cost reflects a roughly 8\% increase in the average cost per cloud token, partly attributable to a lower share of discounted cached inputs. Across the nine equally weighted scenarios, the mean composite score fell from 95.53 to 86.44, a decrease of 9.09 points (Table~\ref{tab:hybrid}). 

\begin{table}[htbp]
\centering
\caption{\textbf{Cloud use and task quality.} We report totals for cloud use and means across scenarios for quality. The lower panel compares mean scores at corresponding turn positions, grouped by hybrid route. In both configurations, prices per million tokens are \$2 for uncached input, \$0.20 for cached input, and \$10 for output.}
\label{tab:hybrid}
\small
\begin{tabular*}{\linewidth}{@{\extracolsep{\fill}}lrrr@{}}
\toprule
\reporttablehead{Metric} & \reporttablehead{Cloud-only} & \reporttablehead{Hybrid} & \reporttablehead{Change} \\
\midrule
Cloud execution tokens & 53,050,404 & 30,447,246 & $-42.61\%$ \\
Cloud API equivalent (USD) & 19.5418 & 12.1052 & $-38.05\%$ \\
Composite score & 95.53 & 86.44 & $-9.09$ points \\
Task completion subscore & 95.18 & 88.59 & $-6.59$ points \\
\midrule
\reporttablehead{Hybrid route} & \reporttablehead{Cloud-only} & \reporttablehead{Hybrid} & \reporttablehead{Turns} \\
\midrule
Device only & 96.12 & 77.60 & 40 \\
Cloud only & 94.90 & 96.02 & 31 \\
Device to cloud within a turn & 96.88 & 94.85 & 8 \\
\bottomrule
\end{tabular*}
\end{table}

\textbf{Scores by Route.}
Device-only turns showed the largest deficit relative to the cloud-only baseline. Among turns that used the cloud, the hybrid score was slightly higher for those routed directly to the cloud and slightly lower for those that switched mid-turn. These comparisons depend on the router's choices and the preceding dialogue. 

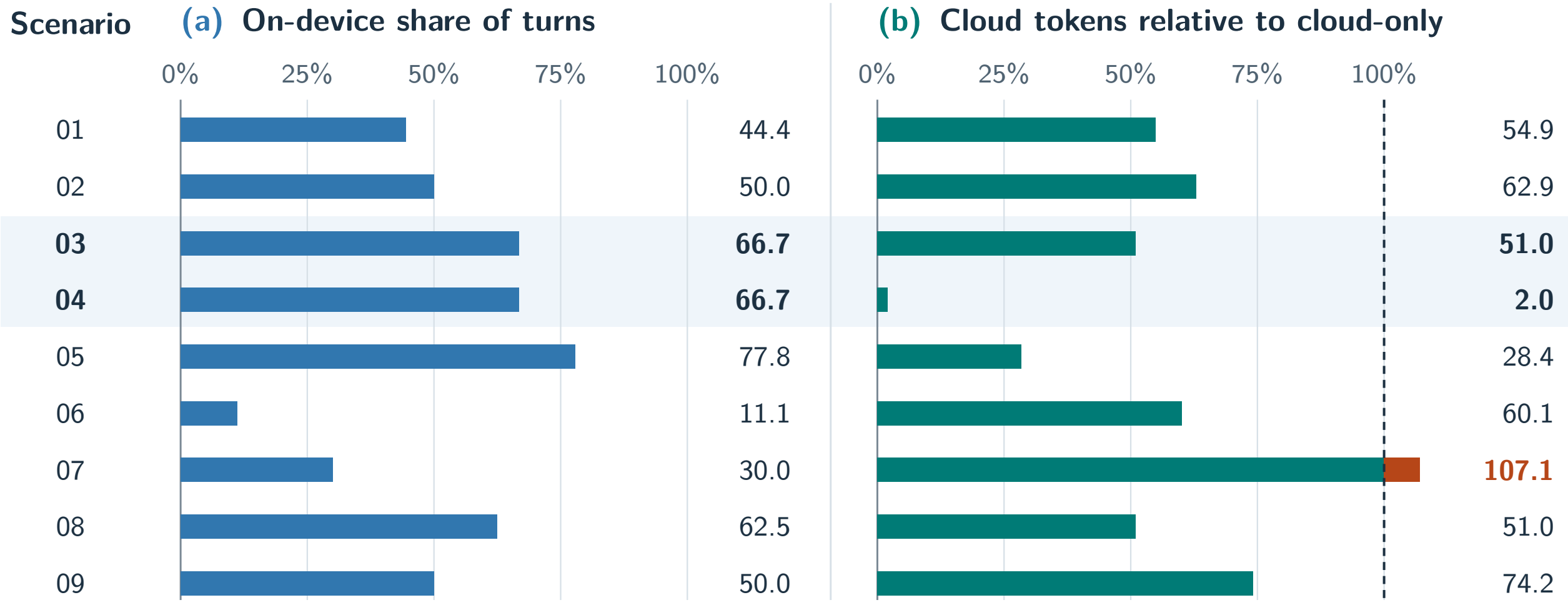
\begin{figure}[htbp]
\centering
\resizebox{\linewidth}{!}{%
\begin{tikzpicture}[x=1bp,y=-1bp,
  every node/.style={inner sep=0pt,outer sep=0pt,text=routeInk,
    font=\sffamily\fontsize{8.5}{10}\selectfont},
  head/.style={font=\sffamily\bfseries\fontsize{9.5}{11}\selectfont},
  tick/.style={text=routeMuted,font=\sffamily\fontsize{8}{9}\selectfont},
  key/.style={font=\sffamily\bfseries\fontsize{8.5}{10}\selectfont}]
  \definecolor{routeInk}{HTML}{1C3041}
  \definecolor{routeMuted}{HTML}{4F6271}
  \definecolor{routeGrid}{HTML}{D7E0E7}
  \definecolor{routeBand}{HTML}{EFF5FA}
  \definecolor{routeBlue}{HTML}{3177AF}
  \definecolor{routeTeal}{HTML}{007B76}
  \definecolor{routeRust}{HTML}{B64618}
  \path[use as bounding box] (0,0) rectangle (470,183);
  \fill[routeBand] (0,65) rectangle (470,98);
  \node[head] at (21,7) {Scenario};
  \node[head,anchor=west] at (54,7) {\textcolor{routeBlue}{(a)}\enspace On-device share of turns};
  \node[head,anchor=west] at (263,7) {\textcolor{routeTeal}{(b)}\enspace Cloud tokens relative to cloud-only};
  \draw[routeGrid,line width=.55bp] (249,1) -- (249,180);
  \foreach \originX in {54,263} {
    \foreach \pct in {0,25,50,75,100} {
      \node[tick] at ({\originX+1.52*\pct},22) {\pct\%};
      \draw[routeGrid,line width=.42bp] ({\originX+1.52*\pct},30) -- ++(0,150);
    }
    \draw[routeMuted!75,line width=.55bp] (\originX,30) -- ++(0,150);
  }
  \foreach \sid/\devicePct/\cloudPct [count=\idx from 0] in {
    01/44.4/54.9,02/50.0/62.9,03/66.7/51.0,04/66.7/2.0,
    05/77.8/28.4,06/11.1/60.1,07/30.0/107.1,08/62.5/51.0,09/50.0/74.2} {
    \pgfmathsetmacro{\rowY}{39+17*\idx}
    \pgfmathtruncatemacro{\isPair}{\idx==2 || \idx==3}
    \ifnum\isPair=1 \tikzset{valueStyle/.style={key}}\else \tikzset{valueStyle/.style={}}\fi
    \node[valueStyle] at (21,\rowY) {\sid};
    \fill[routeBlue] (54,{\rowY-3.6}) rectangle ({54+1.52*\devicePct},{\rowY+3.6});
    \node[anchor=east,valueStyle] at (237,\rowY) {\devicePct};
    \fill[routeTeal] (263,{\rowY-3.6}) rectangle ({263+1.52*\cloudPct},{\rowY+3.6});
    \ifdim\cloudPct pt>100pt
      \fill[routeRust] (415,{\rowY-3.6}) rectangle ({263+1.52*\cloudPct},{\rowY+3.6});
      \node[anchor=east,key,text=routeRust] at (466,\rowY) {\cloudPct};
    \else
      \node[anchor=east,valueStyle] at (466,\rowY) {\cloudPct};
    \fi
  }
  \draw[routeInk,dash pattern=on 2.4bp off 1.8bp,line width=.75bp] (415,30) -- (415,180);
\end{tikzpicture}%
}
\caption{\textbf{Routing and cloud use by scenario.} (a) Share of device-only turns. (b) Cloud tokens under hybrid routing as a percentage of the cloud-only baseline (dashed line). The shaded rows have equal on-device shares. Only scenario 07 exceeds 100\%.}
\label{fig:routing}
\end{figure}

\textbf{Variation Across Conversations.}
Cloud token use fell in eight scenarios (Figure~\ref{fig:routing}). The on-device model handled two thirds of turns in both scenarios 03 and 04, yet cloud token use differed by 49 percentage points relative to their respective baselines. The number of calls and the length of tool outputs vary by turn. Earlier local observations can also enter later cloud requests (Equation~\ref{eq:context}).

\textbf{What Survives a Handoff.}
In an image editor, an eraser drew transparent strokes that left pixels intact. Later cloud edits preserved the bug. In another task, the cloud model distinguished candidate count from the loss decay factor $\gamma$. The on-device model received that explanation in the next turn but set both to one.

In a demonstration separate from the nine scored scenarios (Figure~\ref{fig:card-layout}), the cloud model edited a poker table twice. Between edits, the on-device model explained the layout and answered a question about the game.

\begin{figure}[!htbp]
\centering
\begin{minipage}[t]{0.323\linewidth}
\raggedright\small\reporttablehead{(a) Original layout}\par\vspace{4pt}
\includegraphics[width=\linewidth]{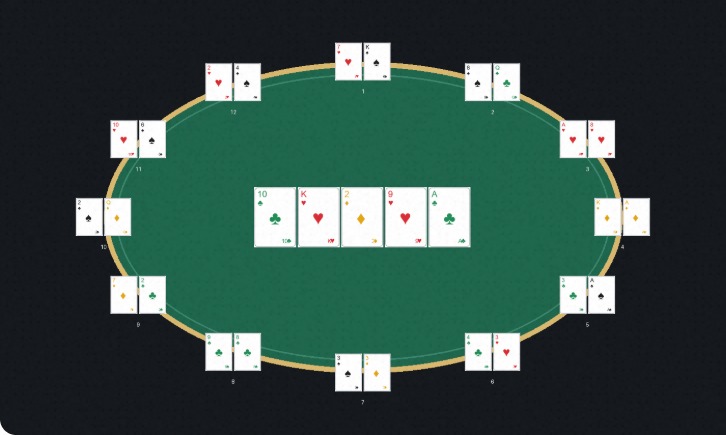}
\end{minipage}\hfill
\begin{minipage}[t]{0.323\linewidth}
\raggedright\small\reporttablehead{(b) Repositioned hands}\par\vspace{4pt}
\includegraphics[width=\linewidth]{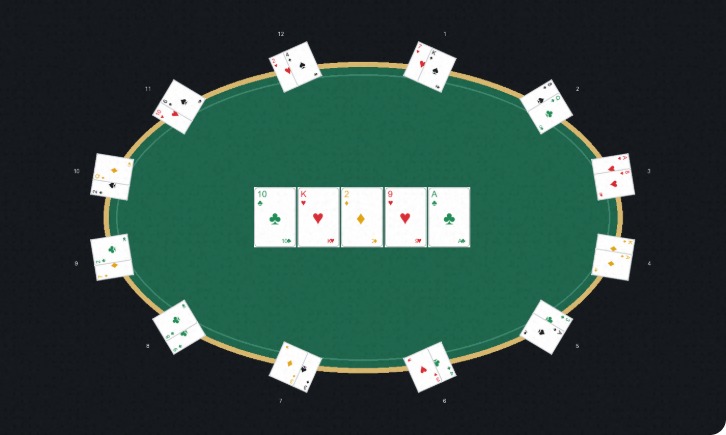}
\end{minipage}\hfill
\begin{minipage}[t]{0.323\linewidth}
\raggedright\small\reporttablehead{(c) Marble and corner labels}\par\vspace{4pt}
\includegraphics[width=\linewidth]{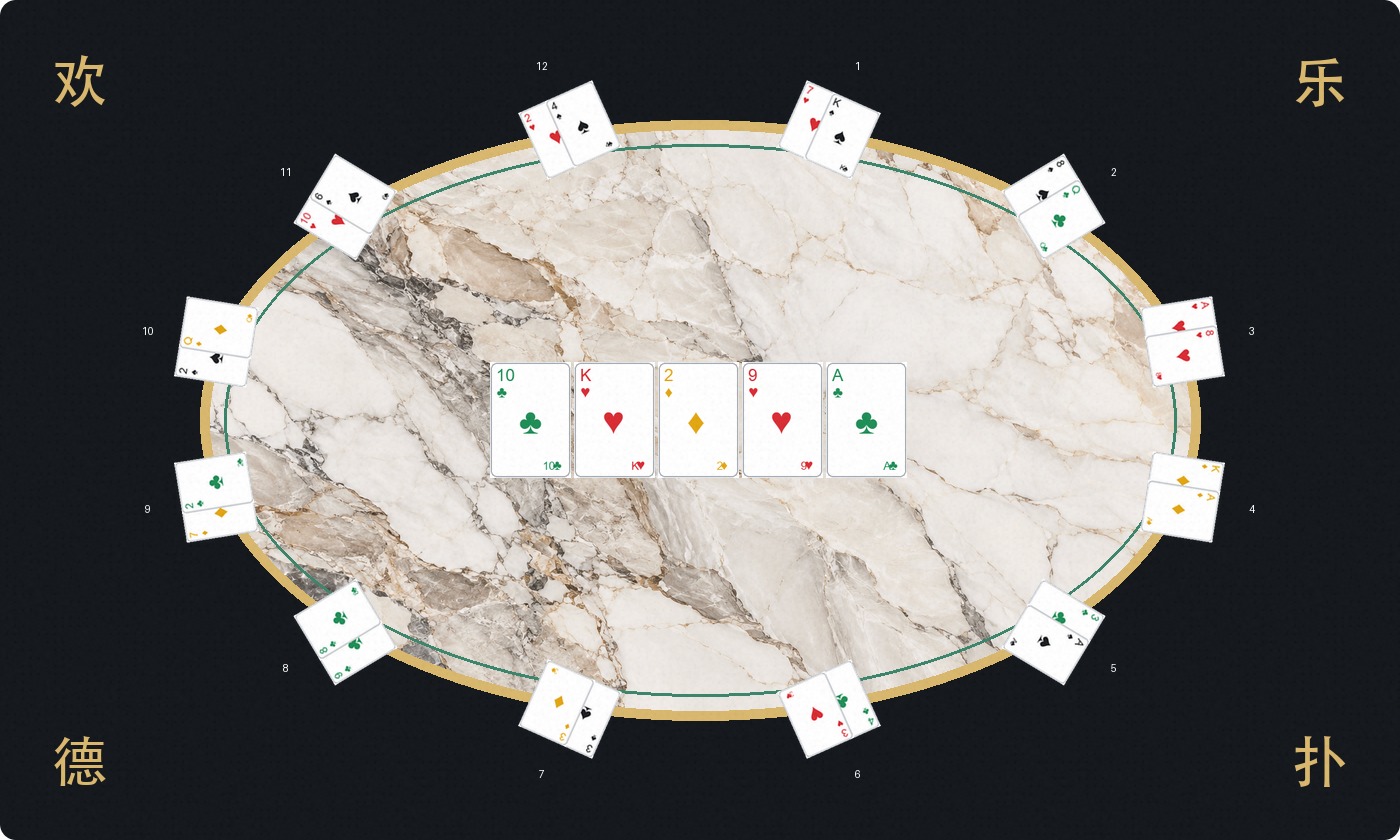}
\end{minipage}
\caption{\textbf{A separate eight-turn poker table demonstration.} The cloud model moved and rotated the hands on turn~2 and added the marble texture and corner labels on turn~5. The on-device model handled five of eight turns, including the final HTML summary. Estimated cloud cost fell by about 65\%, from \$0.33646 (cloud-only) to \$0.11669 (hybrid), assuming 26,000 input tokens on the first cloud-only turn and equal cache hit rates.}
\label{fig:card-layout}
\end{figure}

\subsection{Cloud-Only Evaluation on Desktop Tasks}
\label{sec:cloud}
\textbf{Benchmark Performance.}
On Harness-Bench, WorkX scored 2.91 points higher overall than Codex and scored higher on both general and multimodal tasks (Table~\ref{tab:bench}). On WorkBuddy Bench, WorkX scored higher than Codex on Office and Web tasks and lower on Code and Security tasks.

\begin{table}[htbp]
\centering
\caption{\textbf{Cloud-only benchmark scores.} Both agents used GPT-5.6 Sol (high) on Harness-Bench and GPT-6.1 Luna (medium) on WorkBuddy Bench. Harness-Bench scores come from our Codex run and the original WorkX run. Differences are WorkX minus Codex in points, calculated before rounding.}
\label{tab:bench}
\small
\begin{tabular*}{\linewidth}{@{\extracolsep{\fill}}llrrrr@{}}
\toprule
\reporttablehead{Benchmark} & \reporttablehead{Group} & \reporttablehead{Tasks} & \reporttablehead{Codex} & \reporttablehead{WorkX} & \reporttablehead{Difference} \\
\midrule
Harness-Bench & General    & 274 & 69.04 & 72.00 & $+2.95$ \\
& Multimodal & 26 & 65.15 & 67.58 & $+2.42$ \\
& \textbf{Overall} & \textbf{300} & \textbf{68.71} & \textbf{71.61} & $\mathbf{+2.91}$ \\
\midrule
WorkBuddy Bench & Code     & 80 & 66.12 & 65.44 & $-0.68$ \\
& Office   & 50 & 74.47 & 75.32 & $+0.85$ \\
& Web      & 70 & 53.04 & 58.43 & $+5.39$ \\
& Security & 60 & 53.91 & 52.22 & $-1.69$ \\
\bottomrule
\end{tabular*}
\end{table}

\textbf{Harness-Bench Token Use.}
Across 293 complete pairs, WorkX averaged 10.54\% fewer tokens per task than Codex (231,987 versus 259,323). Totals include cached and uncached input, output, and Codex warm-up. We exclude grading calls and omit pairs with missing usage logs.

\textbf{Visual Quality of Office Artifacts.}
In a separate blinded evaluation, WorkX achieved the best mean rank for spreadsheets (1.63), and QwenWork achieved the best preference index for presentations (2.24) (Table~\ref{tab:office}). Nine raters provided 90 complete spreadsheet rankings across ten prompts. For presentations, we combined slide-level preferences and whole-deck rankings across eight prompts. Figure~\ref{fig:office-examples} shows examples of both formats.\par

\begin{table}[h]
\centering
\caption{\textbf{Blind visual preference for office artifacts.} Lower Excel mean ranks and PowerPoint indices indicate stronger preference. Bold marks the best value in each row. For PowerPoint prompts 1--5, raters chose the best and worst versions of each slide (100 and 0 points, with 50 for unselected versions). For prompts 6--8, they ranked whole decks (100, 66.67, 33.33, 0). The index is $4-3s/100$, where $s$ is the mean of the eight prompt averages. We excluded 12 negative votes for missing slides but still counted missing slides as delivery defects.}
\label{tab:office}
\small
\begin{tabular*}{\linewidth}{@{\extracolsep{\fill}}lrrrrrr@{}}
\toprule
\reporttablehead{Output} & \reporttablehead{Prompts} & \reporttablehead{Raters} & \reporttablehead{WorkX} & \reporttablehead{Codex} & \reporttablehead{QwenWork} & \reporttablehead{WorkBuddy} \\
\midrule
Excel      & 10 &  9 & \textbf{1.63} & 3.29 & 3.13 & 1.94 \\
PowerPoint &  8 & 10 & 2.41 & 2.93 & \textbf{2.24} & 2.39 \\
\bottomrule
\end{tabular*}
\end{table}

\begin{figure}[H]
\centering
\begin{minipage}[t]{0.538\linewidth}
\raggedright\small\reporttablehead{(a) Excel}\quad Sales dashboard\par\vspace{4pt}
\includegraphics[width=\linewidth,trim=40bp 19bp 315bp 20bp,clip]{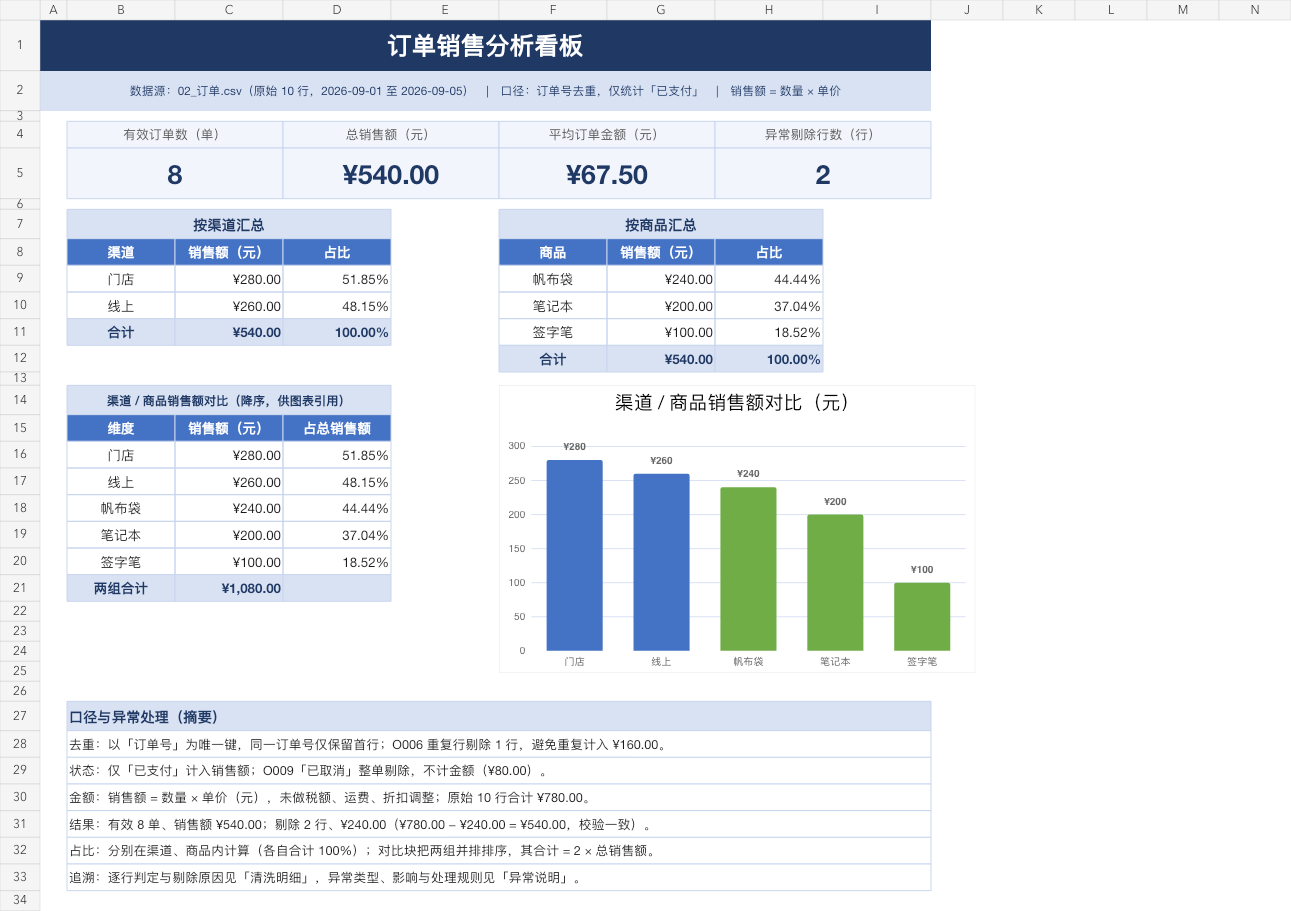}
\end{minipage}\hfill
\begin{minipage}[t]{0.436\linewidth}
\raggedright\small\reporttablehead{(b) PowerPoint}\quad Film club presentation\par\vspace{4pt}
\includegraphics[page=1,width=\linewidth]{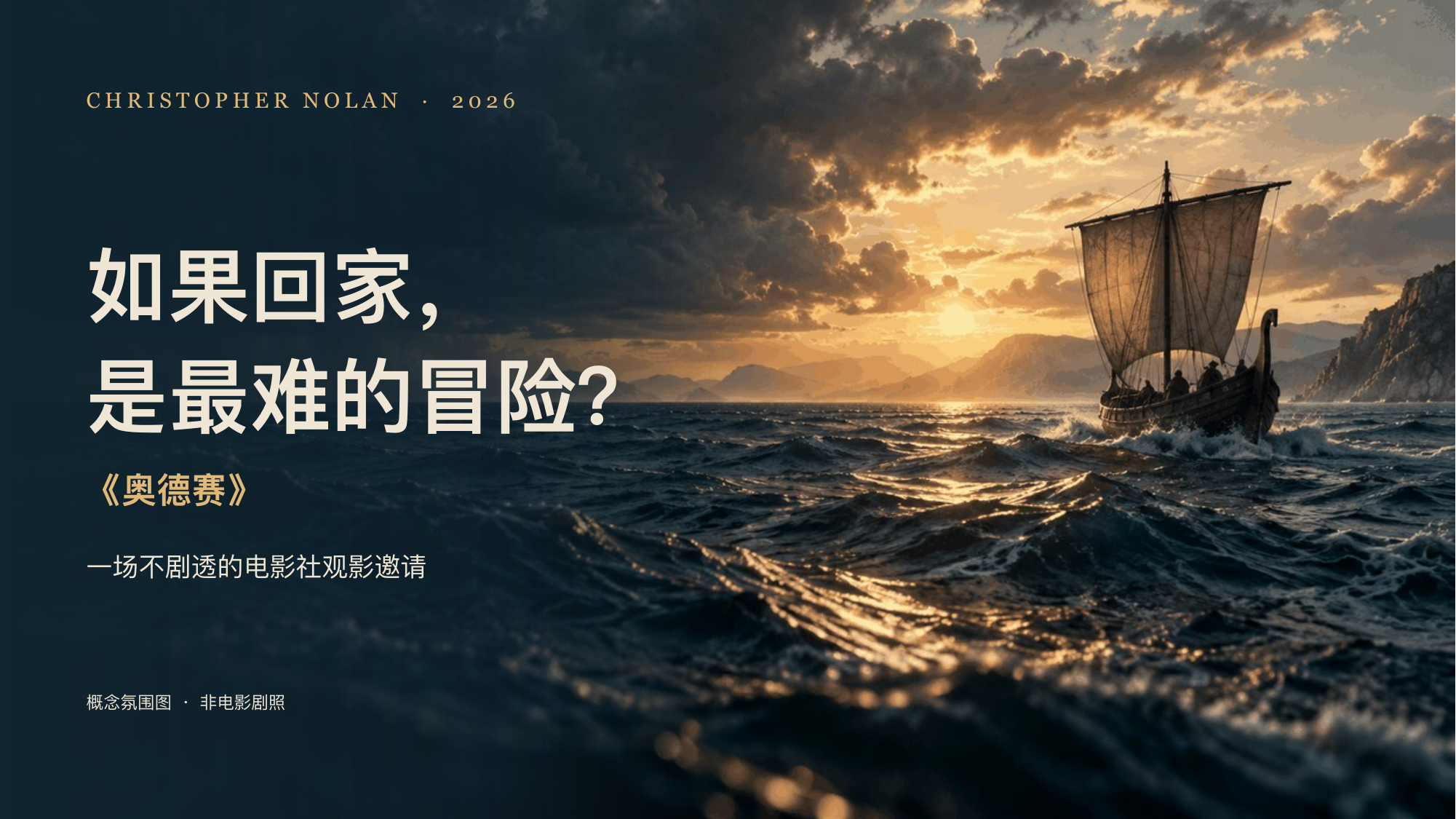}\par\nointerlineskip\vspace{5pt}
\includegraphics[page=2,width=\linewidth]{figures/workx_odyssey.pdf}
\end{minipage}
\caption{\textbf{Selected WorkX outputs.} The dashboard breaks down sales by channel and product and lists excluded orders. The first two slides use concept art to introduce \emph{The Odyssey} to a film club.}
\label{fig:office-examples}
\end{figure}

\textbf{Checking Correctness.}
One warranty workbook showed positive recoveries in individual rows but zero totals for every supplier. Our separate Excel accuracy protocol calls for comparing results with an independent answer key and testing recalculation after input changes. Neither check affects visual preference scores.

\subsection{Analysis of On-Device Inference}
\label{sec:runtime}

\textbf{Decoding Throughput.}
We evaluated both models in MLX on the same set of 68 short prompts spanning 10 task categories, including question answering, mathematical reasoning, and tool calling (Table~\ref{tab:runtime}). Input lengths ranged from 40 to 348 tokens, with generation capped at 256 tokens per prompt. For each model, we used its original BF16 weights with DSpark disabled as the baseline. We enabled DSpark for 4-bit LFM3-1.7B and mixed-precision A3B.

Decoding throughput for LFM3-1.7B increased from 75.04 to 212.25 tokens/s ($2.83\times$). For A3B, throughput increased from 35.32 to 120.16 tokens/s ($3.40\times$). The mixed-precision A3B configuration additionally employed all three verification optimizations described in Table~\ref{tab:device-verify}.

\begin{table}[htbp]
\centering
\caption{\textbf{Decoding throughput and speedup over each model's BF16 baseline.}}
\label{tab:runtime}
\small
\begin{tabular*}{\linewidth}{@{\extracolsep{\fill}}llrr@{}}
\toprule
\reporttablehead{Model} &
\reporttablehead{Weight precision} &
\reporttablehead{Throughput (tokens/s)} &
\reporttablehead{Speedup} \\
\midrule
LFM3-1.7B & BF16 & 75.04 & $1.00\times$ \\
          & 4-bit & 212.25 & $2.83\times$ \\
\midrule
A3B & BF16$^{\dagger}$ & 35.32 & $1.00\times$ \\
    & 3/4/6-bit & 120.16 & $3.40\times$ \\
\bottomrule
\end{tabular*}
\par\smallskip
\begin{minipage}{\linewidth}\footnotesize
$^{\dagger}$\,To load BF16 A3B on the test machine, we enabled LES and set the memory budget to 40\,GB.
\end{minipage}
\end{table}

\textbf{Inference Cost by Architecture and Context Length.}
MiniCPM5-2B uses full attention in all 42 layers, with each layer attending to the entire context at every decoding step. LFM3-1.7B combines 6 full-attention layers, 5 sliding-window attention layers, and 13 gated short-convolution layers. To examine how inference costs scale with context length across these two architectures, we measured throughput, memory use, and GPU power at input lengths of 2K, 16K, and 48K tokens (Table~\ref{tab:device-context}).

\begin{table}[htbp]
\centering
\caption{\textbf{Throughput, memory use, and GPU power at different input lengths.}}
\label{tab:device-context}
\small
\begin{tabular*}{\linewidth}{@{\extracolsep{\fill}}llrrrr@{}}
\toprule
\reporttablehead{Input} &
\reporttablehead{Model} &
\reporttablehead{\shortstack[r]{Prefill\\(tokens/s)}} &
\reporttablehead{\shortstack[r]{Decoding\\(tokens/s)}} &
\reporttablehead{\shortstack[r]{Peak memory\\(GiB)}} &
\reporttablehead{\shortstack[r]{GPU power\\(W)}} \\
\midrule
2K  & MiniCPM5-2B & 4,600 & 132.6 & 1.49 & 14.1 \\
    & LFM3-1.7B   & 6,339 & 176.4 & 0.97 & 12.6 \\
\midrule
16K & MiniCPM5-2B & 3,160 & 90.0  & 2.37 & 19.9 \\
    & LFM3-1.7B   & 5,819 & 159.6 & 1.24 & 13.5 \\
\midrule
48K & MiniCPM5-2B & 1,742 & 56.1  & 3.85 & 24.4 \\
    & LFM3-1.7B   & 4,988 & 126.3 & 1.77 & 14.6 \\
\bottomrule
\end{tabular*}
\end{table}

As input length increased from 2K to 48K tokens, prefill and decoding throughput declined by 62\% and 58\%, respectively, for MiniCPM5-2B, compared with 21\% and 28\% for LFM3-1.7B. During decoding, peak memory use and mean GPU power increased by approximately 2.4\,GiB and 10\,W for MiniCPM5-2B, compared with 0.8\,GiB and 2\,W for LFM3-1.7B. The smaller declines in throughput and slower growth in resource consumption make LFM3-1.7B particularly well suited to desktop agents such as WorkX, where dialogue history and tool outputs accumulate across turns.

\textbf{Speculative Decoding Optimizations.}
We evaluated three verification optimizations for mixed-precision A3B with DSpark enabled in all configurations (Table~\ref{tab:device-verify}). Switching backbone projections to standard MLX quantized matrix multiplication (QMM) yielded the largest incremental gain (11.47\%). We then fused the expert gate and up projections and vectorized the vocabulary projection. Together, the three optimizations increased decoding throughput by 18.29\%, from 101.58 to 120.16 tokens/s.

\begin{table}[htbp]
\centering
\caption{\textbf{Cumulative effect of verification optimizations on A3B decoding throughput with DSpark.}}
\label{tab:device-verify}
\small
\setlength{\tabcolsep}{3pt}
\begin{tabular*}{\linewidth}{@{\extracolsep{\fill}}cccrr@{}}
\toprule
\reporttablehead{\shortstack{QMM-based\\backbone projections}} &
\reporttablehead{\shortstack{Fused expert\\gate/up projections}} &
\reporttablehead{\shortstack{Vectorized\\vocabulary projection}} &
\reporttablehead{\shortstack[r]{Throughput\\(tokens/s)}} &
\reporttablehead{\shortstack[r]{Cumulative\\speedup}} \\
\midrule
- & - & - & 101.58 & Baseline \\
$\checkmark$ & - & - & 113.23 & $1.115\times$ \\
$\checkmark$ & $\checkmark$ & - & 115.87 & $1.141\times$ \\
$\checkmark$ & $\checkmark$ & $\checkmark$ & 120.16 & $1.183\times$ \\
\bottomrule
\end{tabular*}
\end{table}

\textbf{Prefix Reuse and Time to First Token.}
We replayed a 14-turn workload spanning multiple sessions, preserving the original tool outputs. The workload included both consecutive turns within the same session and scenarios in which the agent switched to another session before returning to an earlier one. This setup allowed us to evaluate prefix reuse during continuous interactions and state restoration after session switches.

We measured time to first token (TTFT) under two cache conditions using the same sequence of requests. For the cold-cache run, we cleared the prefix cache before each model call. For the warm-cache run, we prefilled the shared prefix once and retained cached states throughout the replay, including across session switches. Prefix reuse achieved hit rates of over 88\% for both models, reducing mean TTFT by 81.1\% for LFM3-1.7B and 80.6\% for A3B (Table~\ref{tab:device-ttft}).

\begin{table}[htbp]
\centering
\caption{\textbf{Prefix hit rates and mean time to first token in a 14-turn multi-session workload.}}
\label{tab:device-ttft}
\small
\begin{tabular*}{\linewidth}{@{\extracolsep{\fill}}lrrrr@{}}
\toprule
\reporttablehead{Model} &
\reporttablehead{Prefix hit rate} &
\reporttablehead{\shortstack[r]{Cold cache\\TTFT (s)}} &
\reporttablehead{\shortstack[r]{Warm cache\\TTFT (s)}} &
\reporttablehead{\shortstack[r]{TTFT\\reduction}} \\
\midrule
LFM3-1.7B & 88.31\% & 4.19  & 0.79 & 81.1\% \\
A3B       & 88.16\% & 12.14 & 2.35 & 80.6\% \\
\bottomrule
\end{tabular*}
\end{table}

\textbf{Thermal Control Under Sustained Load.}
We ran the same sequence of 20 requests through A3B four times, with thermal control enabled only for the second and third runs. Each run generated 7,391 tokens. Inputs, prefix hit counts, and output lengths matched across runs. Thermal control reduced mean GPU power by 23.5\% and peak fan speed by 36.6\% (Table~\ref{tab:thermal}). The 31.5\% increase in elapsed time largely offset the drop in mean power, leaving total GPU energy consumption nearly unchanged.

\begin{table}[htbp]
\centering
\caption{\textbf{Impact of adaptive thermal control on A3B inference.}}
\label{tab:thermal}
\small
\begin{tabular*}{\linewidth}{@{\extracolsep{\fill}}lrrr@{}}
\toprule
\reporttablehead{Metric} &
\reporttablehead{Off} &
\reporttablehead{On} &
\reporttablehead{Change} \\
\midrule
\multicolumn{4}{@{}l}{\textbf{Temperature}} \\
\quad Peak CPU temperature ($^{\circ}$C) & 82.5 & 80.2 & $-2.3\,^{\circ}$C \\
\quad Peak GPU temperature ($^{\circ}$C) & 94.9 & 93.3 & $-1.6\,^{\circ}$C \\
\midrule
\multicolumn{4}{@{}l}{\textbf{Fan activity}} \\
\quad Peak fan speed (rpm) & 6,196.5 & 3,927.5 & $-36.6\%$ \\
\quad Time above 4,500 rpm (s) & 67.8 & 0.0 & $-67.8$ s \\
\midrule
\multicolumn{4}{@{}l}{\textbf{Power and runtime}} \\
\quad Mean GPU power (W) & 19.77 & 15.13 & $-23.5\%$ \\
\quad Elapsed time (s) & 257.65 & 338.76 & $+31.5\%$ \\
\bottomrule
\end{tabular*}
\end{table}
\section{Conclusion}
\label{sec:conclusion}
We present WorkX, a desktop agent that combines on-device and cloud inference. It enables heterogeneous models to collaborate through task-aware routing, a shared execution history, and model-specific working contexts. Across nine simulated multi-turn conversations, hybrid inference reduces cloud token consumption by 42.61\% and estimated API charges by 38.05\% relative to cloud-only execution. The mean composite score is 86.44 out of 100 for hybrid inference, compared with 95.53 for cloud-only execution. In separate on-device experiments, our optimizations achieve decoding speedups of 2.83$\times$ on LFM3-1.7B and 3.40$\times$ on MiniCPM-V-4.7-35B-A3B over their respective BF16 baselines.

Despite these promising results, WorkX still has room for improvement. The current routing policy relies primarily on request difficulty, without fully accounting for subsequent inference costs and task quality. Our experiments also show that a model taking over a task may fail to follow earlier decisions despite receiving the relevant context. Future work will explore trajectory-aware routing, improve cross-model context management, and further optimize on-device inference. We envision WorkX as a step toward practical personal AI agents that leverage the complementary strengths of on-device and cloud models while balancing capability, efficiency, and privacy.

\section*{Contributions}

Author contributions in the following areas are as follows:
\begin{itemize}[leftmargin=1.5em, nosep]
\item \role{Project Lead}
Yong Wang, Xiangxiang Chu
\item \role{Harness Design}
{\renewcommand{\thefootnote}{\textcolor{black}{\fnsymbol{footnote}}}%
Ziyu Ma\footnote[1]{Equal contribution.},
Bin He\footnotemark[1], Xuecai Hu}

\item \role{On-device Model}
Renda Li, Yiming Hu

\item \role{Client Design}
Hailang Huang, Fei Wei, Guangchao Guo

\item \role{Benchmark \& Evaluation}
Zhihao Chen, Yongjia Yu, Tongwen Huang
\end{itemize}
\begingroup
\setlength{\bibsep}{4pt}
\apptocmd{\thebibliography}{%
  \interlinepenalty=10000\relax
  \parfillskip=.89\linewidth minus .89\linewidth\relax
}{}{}
\providecommand{\doi}[1]{\href{https://doi.org/#1}{\mbox{doi:\nolinkurl{#1}}}}
\newcommand{\paperlink}[2]{\href{#1}{\textcolor{black}{#2}}}
\bibliographystyle{plainnat}
\bibliography{references}
\endgroup
\end{document}